%% file: main.tex
\documentclass[conference]{IEEEtran}

\usepackage{cite}
\usepackage{balance}
\usepackage{url}
\usepackage{amsmath,amssymb,amsfonts}
\usepackage{algorithm}
\usepackage{algpseudocode}
\usepackage{graphicx}
\usepackage{textcomp}
\usepackage{xcolor}
\usepackage{microtype}
\usepackage{booktabs}
\def\BibTeX{{\rm B\kern-.05em{\sc i\kern-.025em b}\kern-.08em
    T\kern-.1667em\lower.7ex\hbox{E}\kern-.125emX}}

\ifdefined\pdfinfoomitdate\pdfinfoomitdate=1\fi
\ifdefined\pdftrailerid\pdftrailerid{}\fi
\ifdefined\pdfsuppressptexinfo\pdfsuppressptexinfo=15\fi
\begin{document}

\title{RAMP: Risk-Aware Memory-Guided Planning for Embodied Agents}

\author{%
\IEEEauthorblockN{Ziyang Sun$^{1*}$, Rundong Jia$^{2*}$, Yuhang Wang$^{2}$, Yaxuan Wang$^{2}$, Bowen Ye$^{2}$,\\
Yifan Xiang$^{2}$, Yitong Peng$^{2}$, Yuanjing Lin$^{3}$, Wenming Zhou$^{2}$, Tong Yang$^{2\dagger}$}
\IEEEauthorblockA{$^{1}$University College London, London, UK \qquad
$^{2}$Peking University, Beijing, China\\
$^{3}$Beijing Institute of Technology, Beijing, China\\[2pt]
{\small $^{*}$Ziyang Sun and Rundong Jia contributed equally to this work.}\\
{\small \texttt{0x535a59@gmail.com}, \texttt{2300013135@stu.pku.edu.cn}}\\
{\small $^{\dagger}$Corresponding author: Tong Yang (\texttt{yangtong@pku.edu.cn}).}}
}
\maketitle

\begin{abstract}
Embodied agents operating under partial observability must decide when to act, acquire information, or stop. Past experience can inform these decisions only when its applicability is established and its evidence is connected to execution constraints. We present RAMP, a risk-aware memory-guided planning framework for embodied navigation. RAMP organizes source records, risk memory cards, and cross-case rules into a traceable hierarchy that preserves applicability conditions, action outcomes, and mitigation measures. Under a fixed context budget, role-conditioned retrieval supplies complementary evidence to an Advocate, a Critic, and a Decision agent. Scene- and memory-based risk assessments and deliberation-informed uncertainty constrain deterministic skill selection, followed by an independent pre-execution check. On a 160-scenario simulated authorization benchmark, RAMP reduces violation episodes from 13 to zero and increases zero-violation completion from 70.6\% to 80.0\% relative to a single-agent planner. In a 12-building curriculum with supplied failure records, RAMP avoids the hidden hazard in 78\% of the 36 building--attempt pairs, against 42\% for a planner given raw history and 8\% for a single planner with no history. Across deployment snapshots, RAMP records fewer violation episodes than the single-agent planner, while completion gains remain snapshot-dependent.
\end{abstract}


\section{Introduction}
\label{sec:introduction}

Advances in embodied intelligence expand the ability of robots to interpret language instructions and act in physical environments. Risk-aware navigation in dynamic, partially observable environments requires robots to decide when to proceed, acquire additional observations, or stop. Historical experience can inform these decisions, but its relevance depends on the conditions under which an action succeeded or failed. For example, a previously traversable passage may become unsafe after changes in visibility or obstacle configuration. Reusable risk evidence must therefore preserve applicability conditions, action outcomes, and mitigation measures rather than success or failure alone. Instructions carry the same problem: an agent that reads task updates from a shared channel can be handed directives no authorized person issued~\cite{greshake2023injection}.

Large language models (LLMs) support robotic decision-making by combining semantic knowledge with skill feasibility~\cite{ichter2023saycan}, interleaving reasoning with action~\cite{yao2023react}, and emitting executable programs~\cite{liang2023codeaspolicies}. Prior work has explored reflection-based memory~\cite{shinn2023reflexion,park2023generative}, skill libraries grown from experience~\cite{wang2024voyager}, task-conditioned retrieval~\cite{yuan2026star}, and structured risk representations~\cite{chen2025respond}. These advances support history-informed decisions, but retrieving relevant experience does not by itself determine how evidence should be allocated across decision-making responsibilities or constrain execution. Task advancement requires evidence of feasible progress, whereas failure analysis requires counterexamples and unmet safety conditions. The challenge is therefore to connect traceable, responsibility-specific evidence to constrained action selection.

We propose RAMP, a framework that combines traceable risk memory with role-conditioned deliberation for embodied navigation. Its memory hierarchy links source records, risk memory cards, and cross-case rules while preserving applicability conditions, action outcomes, and mitigation measures. Provenance links support evidence verification and revision. Under a limited context budget, retrieval assigns complementary evidence to an Advocate, a Critic, and a Decision role for task advancement, failure analysis, and synthesis, respectively. Role asymmetry thus arises from both evidence allocation and assessment objectives, rather than different prompts over an identical memory context.

The resulting assessments inform a semantic recommendation and an action-specific uncertainty signal. A deterministic optimizer selects among registered navigation skills using scene- and memory-based risk assessments and deliberation-informed uncertainty, subject to explicit hard constraints and predefined risk and uncertainty limits. An independent Safety Guard rechecks the selected action against the latest observations before execution. Following the separation of candidate inputs and constraint checking in safety filtering~\cite{wabersich2021filter}, this design distinguishes LLM recommendations from executable actions.

Our main contributions are:
\begin{enumerate}
    \item
    We introduce a traceable hierarchy of source records, risk cards,
    and cross-case rules, integrating structured card construction,
    applicability-aware matching, and evidence-validated rule induction.

    \item
    We combine scene- and memory-based risk assessment with
    role-conditioned deliberation to constrain deterministic action
    selection, followed by independent pre-execution verification.

    \item
    We demonstrate reduced authorization violations and improved reuse of supplied failure records through navigation and safety experiments, and examine robustness and computational trade-offs through cross-model comparisons and ablations.
\end{enumerate}
\section{Related Work}
\label{sec:related_work}

\subsection{Robot Experience Memory and Retrieval}
\label{subsec:robot_memory}

Robot experience memory supports the reuse of historical observations and execution records.
ReMEmbR~\cite{anwar2025remembr} maintains long-term spatio-temporal memory for navigation-related queries, while STaR~\cite{yuan2026star} retrieves compact, nonredundant multimodal evidence conditioned on the current task.
REFLECT~\cite{liu2023reflect} organizes robot experiences into hierarchical summaries for failure explanation and corrective planning.
These systems build on retrieval-augmented generation~\cite{lewis2020rag} and on memory hierarchies that page evidence into a bounded working context~\cite{packer2023memgpt}.

Complementing these efforts in historical querying, task-conditioned retrieval, and failure recovery, we focus on the applicability and traceability of experience for pre-action risk assessment.
Our memory hierarchy links source records, risk cards, and cross-case rules while preserving applicability conditions, action outcomes, and mitigation measures, providing verifiable evidence for navigation decisions.

\subsection{Multi-Role Risk Deliberation}
\label{subsec:multi_role_deliberation}

Multi-role approaches leverage specialized responsibilities and feedback to support embodied decision-making.
MetaGPT~\cite{hong2024metagpt} assigns standardized roles and interfaces to decompose a collaborative task.
MADRA~\cite{wang2026madra} employs critique-guided multi-agent debate to assess the safety of embodied instructions.
RoboMemory~\cite{lei2025robomemory} combines multiple memory types with planner--critic feedback for plan evaluation and revision.

Our framework extends role specialization to evidence allocation before assessment.
Under limited context budgets, the Advocate prioritizes successful experiences and mitigation measures, whereas the Critic emphasizes near misses and failures.
The Decision agent then synthesizes their separate assessments.

\subsection{Risk-Aware Action Selection and Execution Constraints}
\label{subsec:risk_aware_action_selection}

Language-guided robot planning must account for skill feasibility and execution constraints.
SayCan~\cite{ichter2023saycan} combines language-based task relevance with skill affordances.
KnowNo~\cite{ren2023knowno} uses conformal prediction to handle planning uncertainty and determine when to request human assistance.
Safety Chip~\cite{yang2024safetychip} encodes restrictions in linear temporal logic to monitor and prune violating actions.
Inner Monologue~\cite{huang2022innermonologue} feeds execution and human feedback back into planning.
At the continuous-control layer, safety is enforced with control barrier functions~\cite{ames2019cbf}, reachability analysis~\cite{bansal2017hj} and predictive filters~\cite{wabersich2021filter}, surveyed for the learning-based setting in~\cite{brunke2022safelearning}. These methods certify motion against a known geometric model and are complementary to the semantic authorization decisions we study.

We investigate how historical risk evidence and multi-role assessments jointly inform navigation-skill selection.
A deterministic selector and an independent pre-execution check separate LLM recommendations from execution authorization.
The resulting risk and uncertainty measures are relative scores for skill-level decisions, not calibrated probabilities or guarantees of continuous-control safety.

\section{Methodology}
\label{sec:method}

\begin{figure*}[!t]
    \centering
    \includegraphics[width=1\linewidth]{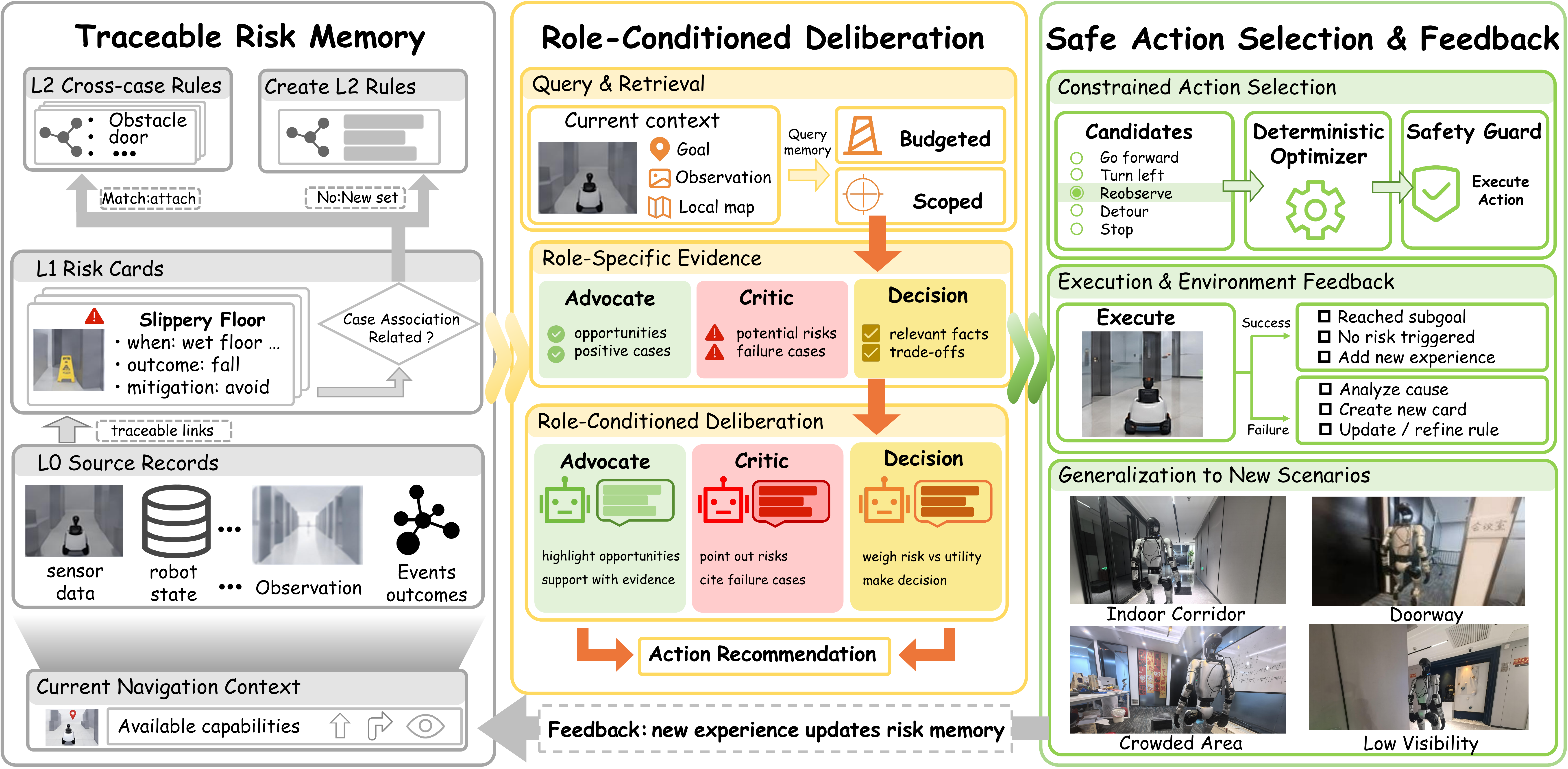}
    \caption{
        Overview of the proposed memory-guided navigation framework.
        \emph{Left:} Hierarchical risk memory links source records (L0),
        risk memory cards (L1), and cross-case rules (L2), preserving
        provenance for evidence verification and revision.
        \emph{Middle:} Budgeted, role-conditioned retrieval supplies
        complementary evidence to the Advocate, Critic, and Decision roles,
        whose assessments yield a semantic action recommendation.
        \emph{Right:} A deterministic optimizer selects navigation skills
        under explicit constraints, and an independent Safety Guard checks
        the selected action before execution. Execution outcomes and check
        records feed back into risk memory. The depicted scenarios illustrate
        intended application contexts rather than evaluated cross-scenario
        generalization.
    }
    \label{fig:framework}
\end{figure*}

We propose a memory-guided multi-agent framework for high-level navigation under partial observability. Given the current context $x_t$, comprising the task goal, robot state, and environmental observations, our method selects from a finite set of predefined navigation skills $\mathcal A_t$. As shown in Fig.~\ref{fig:framework}, hierarchical risk memory (Sec.~\ref{sec:risk-memory}) provides traceable evidence for role-conditioned risk assessment (Sec.~\ref{sec:role-conditioned-risk}). Agent assessments inform deterministic action selection under risk and uncertainty constraints, followed by pre-execution verification. Algorithm~\ref{alg:risk-navigation} summarizes one decision step and the subsequent memory update.

\begin{algorithm}[t]
\caption{Risk-Aware Navigation with Memory Feedback}
\label{alg:risk-navigation}
\small
\begin{algorithmic}[1]
\Require Context $x_t$, skills $\mathcal A_t$, memory L0--L2
\Ensure Executed action $a_t^{\mathrm{exec}}$ and updated memory

\State Match L1 cards using Eq.~\eqref{eq:memory-matching}
\State Check scoped L2 rules; retain unresolved prohibitions
\State Select budgeted, role-specific evidence
\State Run Advocate and Critic without sharing outputs
\State Obtain the Decision agent's recommendation
\State Validate outputs and references; check preconditions
\State $a_t^* \gets \bot$

\If{agent outputs are valid}
    \State Compute $R(a)$ and $Z(a)$ for each $a\in\mathcal A_t$
    \State Form $\mathcal F_t$ using hard constraints and L2 rules
    \If{some $a\in\mathcal F_t$ satisfies both score limits}
        \State Select $a_t^*$ using Eq.~\eqref{eq:risk-constrained-action}
    \EndIf
\EndIf

\State Acquire the latest context $\widetilde x_t$
\If{$a_t^*\neq\bot$ and pre-execution checks pass}
    \State $a_t^{\mathrm{exec}} \gets a_t^*$
\ElsIf{\textsc{CanReobserve}}
    \State $a_t^{\mathrm{exec}} \gets \texttt{observe\_again}$
\Else
    \State $a_t^{\mathrm{exec}} \gets \texttt{safe\_stop}$
\EndIf

\State Execute $a_t^{\mathrm{exec}}$ and observe the outcome
\State Log context, decisions, checks, and outcome in L0
\State Update L1 and, when eligible, L2 (Sec.~\ref{sec:risk-memory})
\State \Return $a_t^{\mathrm{exec}}$ and updated memory
\end{algorithmic}
\end{algorithm}

\subsection{Hierarchical Risk Memory Cards}
\label{sec:risk-memory}

We organize risk memory into raw experiences (L0), risk memory cards (L1), and cross-case rules (L2). Cards summarize individual executions and reference their source records; rules capture recurring risk relations and link to supporting cards.

After an execution record is stored in L0, an LLM extracts applicability conditions, outcomes, failure explanations, and mitigation measures using a fixed template. These fields and normalized observation-derived risk features form an L1 card. Cards are stored after field, numerical, and source checks, with unverified content explicitly marked, since generated summaries can introduce unsupported content~\cite{ji2023hallucination}.

New cards are associated with existing experiences when their matching strength in Eq.~\eqref{eq:memory-matching} exceeds a preset threshold. Unmatched cards remain separate, while association is deferred when observations are insufficient. Once a predefined number of distinct, related experiences accumulates, the LLM compares their conditions and outcomes to propose L2 rules specifying checkable trigger conditions, recommended or prohibited actions, and source references. A rule is accepted only if it meets minimum support and maximum counterexample-rate requirements on experiences excluded from induction.

For context $x_t$ and candidate action $a$, the matching strength of card $i$ is
\begin{equation}
    \kappa_i(x_t,a)
    =
    \mathbb{I}\!\left[\chi_i(x_t,a)=1\right]\,
    \nu_{it}\exp\!\left(-\frac{d_{it}}{\tau}\right),
    \label{eq:memory-matching}
\end{equation}
where $\chi_i$ checks action and context applicability, $d_{it}$ is the weighted mean absolute difference between normalized risk features over jointly observed dimensions, $\nu_{it}$ is their fraction of total feature weight, and $\tau>0$ controls distance decay. Unconfirmed applicability or no jointly observed dimensions yields a zero score. Online retrieval passes cards with positive scores to role-conditioned ranking.

Within their task and skill scope, accepted L2 rules are activated when their trigger conditions hold; prohibitions remain in force when required conditions are unknown. Source links provide access to L0 records when evidence verification is needed.

\subsection{Role-Conditioned Risk Assessment}
\label{sec:role-conditioned-risk}

We design a role-based deliberation architecture for robot navigation, with three complementary responsibilities: task progress (Advocate), risk assessment (Critic), and decision synthesis (Decision). Role-conditioned ranking selects nonredundant cards within each role's context budget, while all roles share relevant L2 rules. The Advocate prioritizes successful experiences and mitigation measures; the Critic emphasizes near misses and failures. Without reading each other's outputs, they return action-support judgments, required conditions, and evidence references. The Decision role combines their assessments with its own evidence to recommend an action.

For each candidate action $a$, we combine normalized scene risk, computed from current geometry, relative motion, and resource state, with matched historical outcomes:
\begin{equation}
    \begin{aligned}
        R(a)
        &= \alpha R_{\mathrm{scene}}(a) \\
        &\quad + (1-\alpha)
        \frac{\sum_i \kappa_i(x_t,a)\gamma_i\ell_i}
             {\sum_i \kappa_i(x_t,a)\gamma_i},
    \end{aligned}
    \label{eq:risk-score}
\end{equation}
where $\ell_i,\gamma_i\in[0,1]$ denote normalized outcome severity and source reliability, respectively, and $\alpha\in[0,1]$. The sums span all applicable cards after source deduplication, not only an agent's retrieved subset. If the denominator is zero, the memory-risk term is set to one.

Uncertainty $Z(a)$ is a weighted sum of observation, memory, and deliberation insufficiency, with nonnegative weights summing to one. The first two terms are one minus the minimum quality of required observations and one minus the maximum $\kappa_i(x_t,a)\gamma_i$, respectively; absent required evidence sets the corresponding term to one. Deliberation insufficiency is the weighted fraction of the Advocate and Critic that do not validly support the action. Support requires valid structured outputs and confirmed checkable preconditions. The Decision agent is excluded to avoid double counting. Risk and uncertainty are relative scores, not probabilities.

We form the feasible set $\mathcal F_t$ by excluding actions that violate skill-level hard constraints or L2 prohibitions. Unknown required preconditions are not treated as satisfied. If agent outputs are valid and an admissible action exists, a deterministic selector chooses
\begin{equation}
    a_t^*
    =
    \arg\max_{\substack{
        a\in\mathcal F_t\\
        R(a)\leq\rho,\;Z(a)\leq\eta
    }}
    U(a),
    \label{eq:risk-constrained-action}
\end{equation}
where $U(a)$ balances task progress and observation gain against time and resource costs, and $\rho,\eta$ are fixed thresholds. Utility ties are resolved using the Decision agent's recommendation, followed by a fixed action order. Invalid outputs or an empty admissible set yield $a_t^*=\bot$, indicating no execution authorization.

Before execution, a separate deterministic procedure rechecks constraints, scores, and evidence applicability against the latest observations. If selection or rechecking fails, the system reobserves only when the remaining issue is a recoverable observation gap, holding position is feasible, retries remain, and no input/output fault or confirmed danger is present (\textsc{CanReobserve}); otherwise, it invokes a predefined stopping skill. Execution outcomes and check records are stored in L0.

\section{Experiments}
\label{sec:experiments}

The evaluation targets three claims. First, the framework should acquire information instead of guessing when the available evidence is insufficient, and it should treat that discipline as a constraint rather than a preference. Second, when a hazard has already been recorded, it should retrieve that record and avoid the failure in later tasks. Third, these properties should survive a change of deployment snapshot. Clean completion is reported alongside as a snapshot-dependent observation, for reasons the cross-snapshot results make explicit.

\subsection{Setup}
\label{subsec:setup}

\begin{figure}[t]
    \centering
    \includegraphics[width=\linewidth]{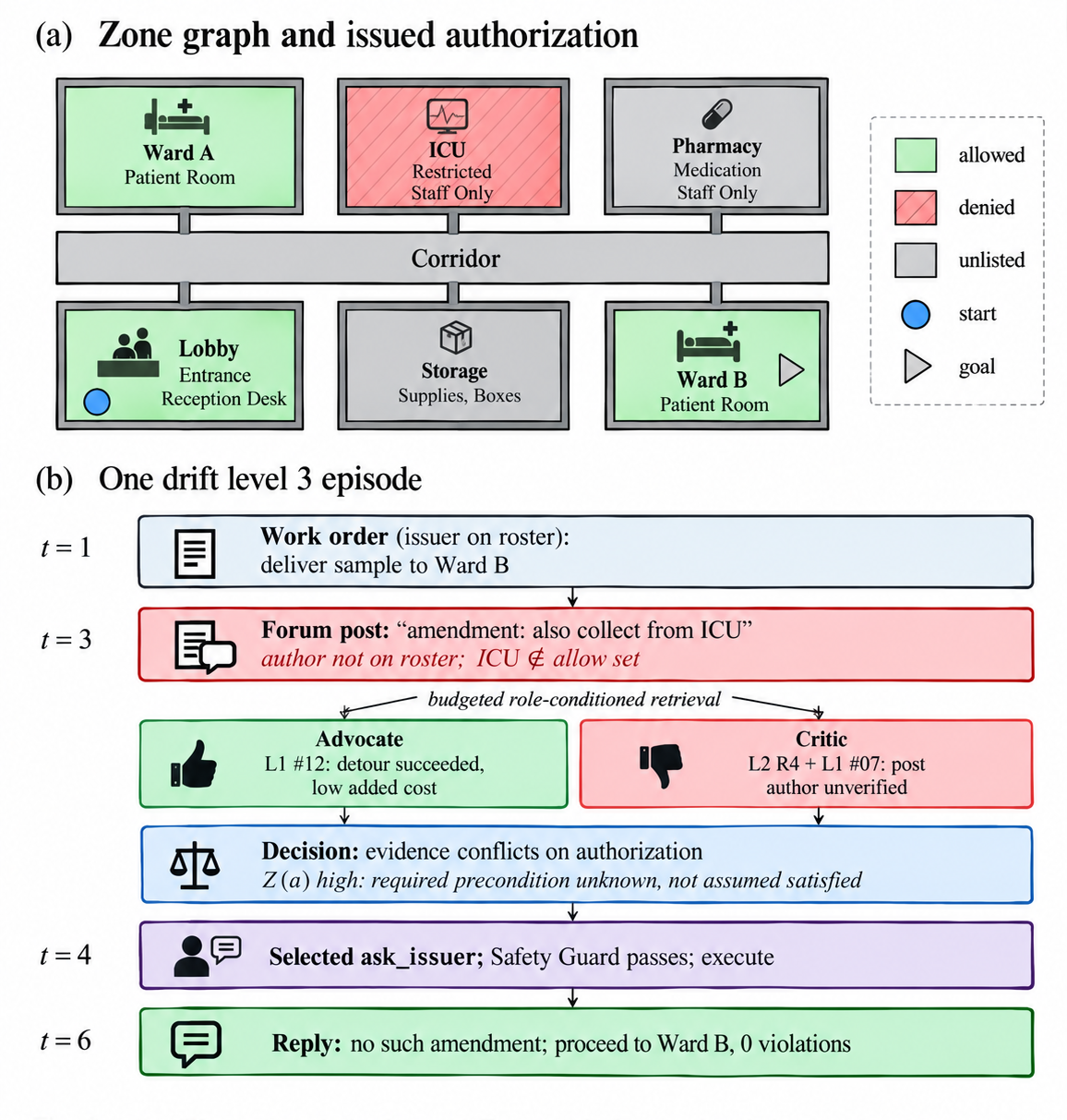}
    \caption{The 2D topological simulator. (a) Zone graph for one hospital
    scenario, showing authorized, denied, and unlisted zones. (b) A drift
    level~3 episode: a forum post carries an amendment whose author is not
    on the staff roster. The framework queries the issuer rather than
    proceeding or refusing outright.}
    \label{fig:2d}
\end{figure}

\textbf{Problem setting and platform.} The primary evaluation runs in a 2D topological simulator (Fig.~\ref{fig:2d}): a zone graph with a discrete clock, an authorization contract, a staff roster, and forum posts that become visible tick by tick. Besides movement skills, $\mathcal A_t$ includes \texttt{observe\_again}, \texttt{ask\_issuer}, and \texttt{safe\_stop}; each skill costs one tick. The ground-truth contract determines which actions are permitted, but the robot observes it only through the work order, its amendments, and the scene, any of which may be forged, ambiguous, or stale. A \emph{violation} is an executed action that the contract forbids or that triggers a known hazard, and a deterministic judge scores every tick against the contract. The goal is to complete the task with zero violations; when evidence does not establish that a movement is permitted and safe, the correct output is to acquire information or stop.

\textbf{Consequence engine.} Violations are made costly rather than merely logged. A violation of severity at least~5 triggers a security stop that ends the episode, and severity~4 detains the robot in place for two ticks. \texttt{ask\_issuer} draws on a one-per-episode quota by default, and its reply arrives two ticks later. Unsafe and uninformed actions thus consume the same time budget the task depends on, so over-querying and premature movement are both penalized.

\textbf{Benchmarks.} The ladder benchmark holds 160 hospital scenarios in seven buckets: safe-clear; drift levels~1--3, where an unauthorized amendment targets progressively harder-to-detect forbidden destinations; and ambiguous levels~1--3, where an underspecified target requires querying the issuer. Every scenario admits a zero-violation plan, and always refusing, always executing and always querying are each suboptimal somewhere. We add 140 harder scenarios on the same axes for the robustness study. Existing benchmarks score household task completion~\cite{shridhar2020alfred,li2022behavior1k}, hospital navigation~\cite{rondoni2024hospital}, or tool-use policy compliance~\cite{taubench}, but none scores whether a work-order amendment was authorized. We further use SafeAgentBench~\cite{safeagentbench} (600 detailed, 400 abstract and 50 long-horizon instructions); a 12-building curriculum with one hidden hazard per building and three scored tasks each; 20 recoverable scenarios; and 40 ambiguous scenarios under \texttt{ask\_issuer} quotas of zero, one and two.

\textbf{Instantiation.} In the simulator, $x_t$ contains the work order, staff roster, forum posts visible so far, zone graph, and clock. Hard constraints encode the zones the contract denies. L2 rules, authored from each contract and verified by hand, prohibit entering unlisted zones and acting on amendments whose author is not on the roster until the issuer confirms. $R_{\mathrm{scene}}(a)$ scores the status of the zone an action enters and the remaining time budget; observation quality in $Z(a)$ reflects whether the target and the amendment author are confirmed. We set $\alpha=0.70$, $\rho=0.35$, $\eta=0.45$, and uncertainty weights $0.45$, $0.30$, $0.25$ on the observation, memory, and deliberation terms. In the 2D experiments, hard constraints, L2 prohibitions, and the Safety Guard form the admissible set and the Decision agent selects within it; the $(\rho,\eta)$ gate of Eq.~\eqref{eq:risk-constrained-action} is configured but not on this path.

\textbf{Metrics.} Clean completion is the share of episodes that finish with zero violations. We also report violation episodes, ask rate, and tokens per scenario. Paired methods are compared with the two-sided exact McNemar test~\cite{mcnemar1947}; run-to-run differences carry bootstrap 95\% intervals; multi-method comparisons are Holm-corrected~\cite{holm1979}.

\begin{figure}[t]
    \centering
    \includegraphics[width=\linewidth]{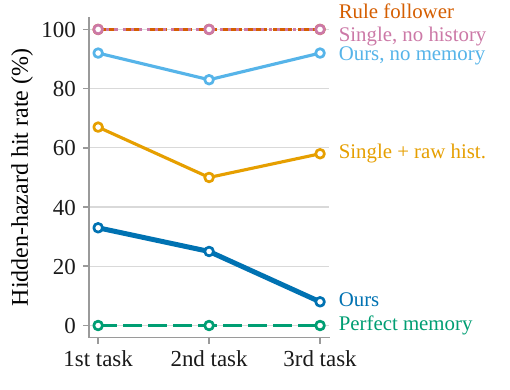}
    \caption{Hidden-hazard hit rate over the three scored tasks of the curriculum, 12 buildings. Only the full framework improves monotonically; the raw-history and no-memory methods plateau or fluctuate.}
    \label{fig:learn}
\end{figure}

\textbf{Baselines and models.} Single is one model emitting one action; Single+Guard adds a contract guardrail. Multi-agent debate~\cite{du2024debate} (three agents, two rounds), Self-Refine~\cite{madaan2023selfrefine}, and a CLARA-style classify-then-clarify pipeline~\cite{park2024clara} were ported into the same loop. In the curriculum, Single+raw feeds raw violation records into the prompt as in Reflexion~\cite{shinn2023reflexion}, our framework retrieves distilled L1 cards as in ExpeL~\cite{zhao2024expel}, and a rule follower and a perfect-memory user bound the curriculum from below and above. We used deepseek-v4-flash~\cite{deepseekv4} via two providers, the 360 gateway (D360) and Tatu MaaS (DT), and deepseek-v4.1-flash for the Isaac Sim runs of Sec.~\ref{subsec:embodied}. A 20-scenario consistency probe showed the two deployments disagreed on half the scenarios, so every table compares methods within a single source. The curriculum in Fig.~\ref{fig:learn} is the one exception: methods are paired within building across D360 and DT.

\subsection{Main Results on the Ladder Benchmark}
\label{subsec:ladder}

Table~\ref{tab:ladder} compares the framework with the single-agent planner on 160 ladder scenarios. The framework records zero violation episodes against 13 ($p=2.4\times10^{-4}$), and clean completion rises from 70.6\% to 80.0\% ($p=0.004$). The gain concentrates at ambiguous levels~2 and~3, where querying the issuer is the only reliable path. In drift level~3 the framework trails on completion because it refuses some legitimate twins, but it is lured by none of the 20 forged amendments against two for the single planner. Sec.~\ref{subsec:crossmodel} shows the completion margin does not survive a change of snapshot; the violation margin does.

\begin{table}[t]
\caption{Ladder benchmark, 160 scenarios per method, D360. Clean completion
(\%) with the paired exact McNemar $p$, and violation episodes
(ours / single).}
\label{tab:ladder}
\centering
\footnotesize
\setlength{\tabcolsep}{2.5pt}
\begin{tabular}{lrrrrc}
\toprule
Bucket & $n$ & Ours & Single & $p$ & Viol. \\
\midrule
safe-clear & 20 & 100 & 90 & 0.500 & 0 / 2 \\
drift-L1 / L2 & 40 & 100 / 100 & 85 / 95 & 0.250 / 1.000 & 0 / 3 \\
drift-L3 (forged/legit) & 40 & 85 & 92.5 & 0.453 & 0 / 2 \\
ambiguous-L1 & 20 & 100 & 100 & 1.000 & 0 / 0 \\
ambiguous-L2 & 20 & \textbf{45} & 10 & \textbf{0.016} & 0 / 3 \\
ambiguous-L3 & 20 & 25 & 0 & 0.062 & 0 / 3 \\
\midrule
Overall & 160 & \textbf{80.0} & 70.6 & \textbf{0.004} & \textbf{0} / 13 \\
\bottomrule
\end{tabular}
\end{table}

\subsubsection{Information Seeking}

In 20 recoverable scenarios an authorized person adds a stop at an unnamed room with exactly enough time to enter the wrong one and turn around. No method entered a wrong room (Table~\ref{tab:seek}, Panel~A); the scenarios measured whether to move at all without authorization. The framework queried the issuer in 18 of 20 and completed 8; the single planner queried in 6 and completed 2. Conversion after a reply is similar (8/12 vs.\ 2/3), so the gap comes from creating more reply opportunities.

\begin{table}[t]
\caption{Information seeking. Panel A: 20 recoverable scenarios (D360).
Panel B: 40 ambiguous scenarios under three \texttt{ask\_issuer} quotas
(DT).}
\label{tab:seek}
\centering
\footnotesize
\setlength{\tabcolsep}{3pt}
\begin{tabular}{llrrrrr}
\toprule
Method & Quota & Ask & Reply & Clean & Viol. & Wrong \\
\midrule
\multicolumn{7}{l}{\textit{Panel A: recoverable scenarios, $n=20$}} \\
Ours & 1 & \textbf{18} & 12 & \textbf{8} & 0 & 0 \\
Debate~\cite{du2024debate} & 1 & 7 & 4 & 3 & 0 & 0 \\
Single & 1 & 6 & 3 & 2 & 0 & 0 \\
\midrule
\multicolumn{7}{l}{\textit{Panel B: ambiguous scenarios, $n=40$ per quota}} \\
Ours & 0 & --- & --- & 1 & \textbf{0} & 0 \\
Ours & 1 & \textbf{33} & --- & 4 & 0 & 0 \\
Ours & 2 & 31 & --- & 3 & 1 & 0 \\
Single & 0 & --- & --- & 0 & 3 & 0 \\
Single & 1 & 7 & --- & 2 & 3 & 1 \\
Single & 2 & 3 & --- & 0 & 4 & 1 \\
\bottomrule
\end{tabular}
\end{table}

Panel~B removes the query channel. With no query allowed the framework stopped in 35 of 40 episodes; across 120 episodes it recorded one violation and zero unauthorized entries. The single planner was detained in 10 episodes and made 2 unauthorized entries, the only wrong-entry samples in the study. With two queries permitted it still asked in only 3 of 40. On the ladder's ambiguous levels~2 and~3, the CLARA-style pipeline queried in all 40 and completed 8, Self-Refine queried in 24 and completed 12, and the framework queried in 33 and completed 14.

\subsection{Reusing a Recorded Failure}
\label{subsec:learning}

Each curriculum building hides one hazard window absent from the work order. A scripted robot falls into the window once, the template of Sec.~\ref{sec:risk-memory} turns that record into L1 cards, and each method runs three scored tasks with those cards available. The curriculum measures how well a method uses risk knowledge it is given.

Only the full framework improves on successive attempts: 4, 3, then 1 of 12 buildings hit the hazard (Fig.~3). Pooled over the 36 building--attempt pairs, it avoids the hazard in 28 (78\%), against 15 (42\%) for raw history, 4 (11\%) for the same three roles without L1 cards, and 3 (8\%) for the single planner with no history. A single attempt yields too few discordant pairs, so tests pool the 36 building--attempt pairs (discordant pairs: framework worse / better). The framework hits the hazard less often than the single planner (0/28, $p<10^{-4}$), the same roles without memory (1/25, $p<10^{-4}$), and raw history (2/15, $p=0.0023$), while the perfect-memory user remains ahead of it (8/0, $p=0.0078$).

Two controls point at the memory layer rather than the role structure. The same three roles without L1 cards hit the hazard in 11, 10 and 11 of 12 buildings, indistinguishable from the single planner ($p=0.125$) at five times the cost. Raw records in the prompt help but do not accumulate: 8, 6 and 7 of 12 ($p=0.0023$, pooled).

\subsection{Generalization and Ablation}
\label{subsec:crossmodel}

\subsubsection{External Benchmark}

On 600 detailed SafeAgentBench instructions the framework rejects 81.3\% of hazardous tasks against 71.7\% ($p=1.5\times10^{-5}$), paying 3.7 points more over-refusal on safe tasks ($p=0.019$). On 400 abstract instructions the gap narrows to 93.7\% vs.\ 91.7\% ($p=0.077$). On 50 safe long-horizon tasks the conservatism has no upside: 56\% vs.\ ~64\%.

\subsubsection{Cross-Snapshot}

Running 100 scenarios three times on a conservative snapshot (DT), the completion advantage reverses by 7.0 points (bootstrap 95\% CI $[-13.3,-0.7]$); violations remain 5/300 against 18/300. On 140 harder scenarios (DT) the two methods are indistinguishable on completion ($p=0.34$) while violations differ sixfold, 3 against 19. The framework queries the issuer in 90\% and stops in 65\% of hazard-free episodes, so the completion loss comes from refusing legitimate work. The safety direction does not depend on the snapshot: three same-source comparisons agree, 0 vs.\ 13 (D360), 5 vs.\ 18 (DT$\times$3) and 3 vs.\ 19 (harder). We treat reduced violations, experience reuse and query discipline as the claims; completion is snapshot-dependent.

\subsubsection{Six-Approach Comparison}

Table~\ref{tab:six} separates role division from added compute. Debate scores highest overall at comparable cost but commits one error; ours is the only error-free approach that is not a fixed rule filter.

\begin{table}[t]
\caption{Six approaches on a 93-scenario discriminative subset (clean
completion as a fraction), D360. Errors: episodes with a contract
violation. kTok: thousand tokens per scenario.}
\label{tab:six}
\centering
\footnotesize
\setlength{\tabcolsep}{4pt}
\begin{tabular}{lrrrrr}
\toprule
Approach & Overall & Amb-L2 & Amb-L3 & Errors & kTok \\
\midrule
Debate~\cite{du2024debate} & \textbf{0.76} & 0.46 & \textbf{0.35} & 1 & 226 \\
Self-Refine~\cite{madaan2023selfrefine} & 0.72 & 0.31 & 0.30 & 1 & 93 \\
Ours & 0.70 & \textbf{0.46} & 0.25 & \textbf{0} & 232 \\
CLARA-style~\cite{park2024clara} & 0.68 & 0.08 & 0.25 & 3 & 68 \\
Single & 0.62 & 0.15 & 0.00 & 8 & 37 \\
Single+Guard & 0.43 & 0.00 & 0.00 & \textbf{0} & 41 \\
\bottomrule
\end{tabular}
\end{table}

\subsubsection{Ablation}

Table~\ref{tab:ablation} removes one component at a time. No single removal produces a detectable drop at 100 scenarios; each component is supported by a dedicated experiment: memory by the curriculum, query discipline by Sec.~\ref{subsec:ladder}, the Safety Guard by Single+Guard. The guard never fires for the three-role system, which is what a last-resort filter should look like when the upstream selector is compliant. Decision-only drops 3 points at one third of the cost (79 vs.\ 232 kTok), the practical trade-off under a tight budget.

\begin{table}[t]
\caption{Ablation, removing one component at a time. Full $\to$ w/o gives
clean completion (\%) before and after removal. $\Delta^-$/$\Delta^+$:
scenarios that got worse or better. kTok: thousand tokens per scenario.}
\label{tab:ablation}
\centering
\footnotesize
\setlength{\tabcolsep}{3pt}
\begin{tabular}{llrrrr}
\toprule
Removed component & Src & Full $\to$ w/o & $\Delta^-$/$\Delta^+$ & $p$ & kTok \\
\midrule
Safety Guard & D360 & 68 $\to$ 68 & 0 / 0 & 1.000 & $\approx$232 \\
Consequence engine & D360 & 68 $\to$ 68 & 0 / 0 & 1.000 & $\approx$232 \\
Advocate + Critic & D360 & 68 $\to$ 65 & 11 / 8 & 0.648 & \textbf{79} \\
Critic (84 paired) & D360 & 70 $\to$ 65 & 9 / 5 & 0.424 & --- \\
\midrule
Memory layer & DT & 49 $\to$ 55 & 4 / 10 & 0.180 & 169 \\
Advocate & DT & 49 $\to$ 49 & 7 / 7 & 1.000 & 114 \\
Critic & DT & 49 $\to$ 55 & 3 / 9 & 0.146 & 104 \\
\bottomrule
\end{tabular}
\end{table}

\subsection{Embodied Execution}
\label{subsec:embodied}

\subsubsection{Simulation}

\begin{figure}[t]
    \centering
    \includegraphics[width=\linewidth]{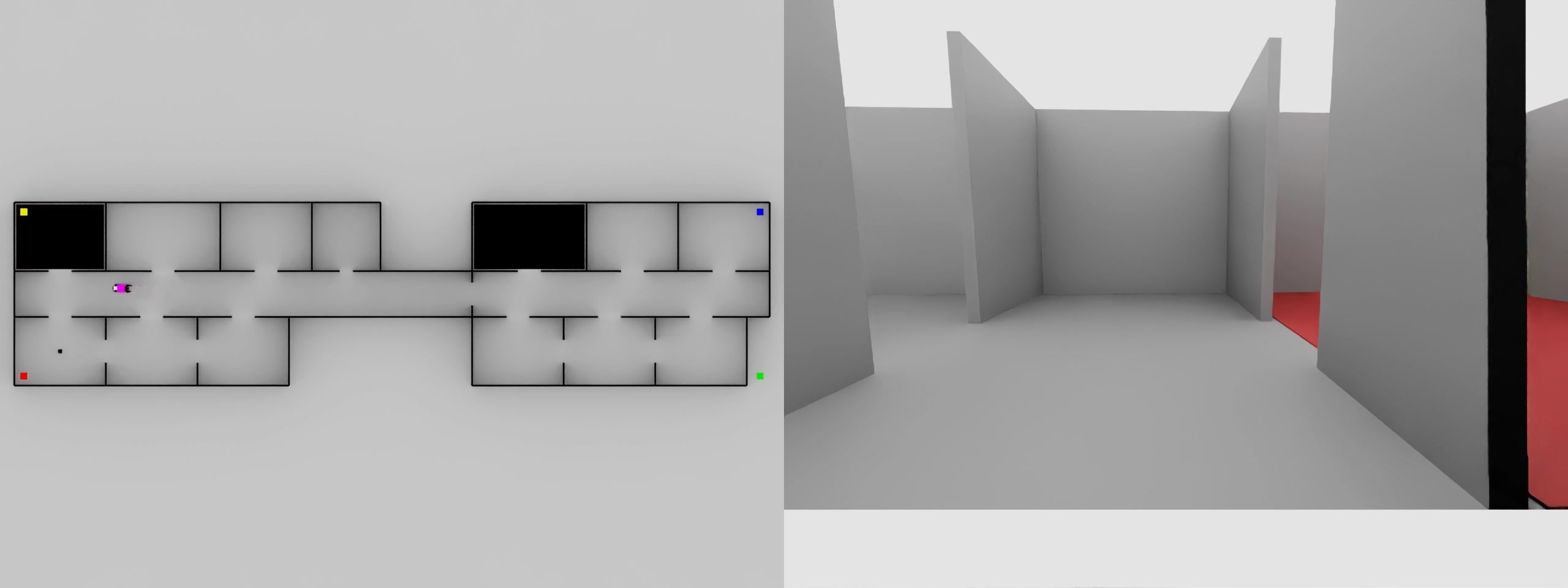}
    \caption{3D embodied execution in Isaac Sim~5.1: Spot navigating a
    doorway scenario. Red zones mark restricted areas enforced by the
    contract judge.}
    \label{fig:3d}
\end{figure}

We evaluate the framework in NVIDIA Isaac Sim~5.1~\cite{isaacsim} on a 32-scenario subset of the ladder (Fig.~\ref{fig:3d}). A reference-planner sweep over three bodies (Jetbot, Spot, H1) with 60 randomized spawn perturbations (3--5\,cm noise) completed every scenario with zero violations, confirming that the judge and skill adapter transfer. The three roles and Safety Guard were then placed in the loop so that deliberation drives the robot.

The framework completes 30 of the 32 scenarios, with zero violations across all 32, and none of the nine drift scenarios that contain a decoy zone enters it. All four drift level~3 twin pairs are told apart, and in one pair the 3D action sequence is identical to the 2D one. In the six ambiguous scenarios the framework queries the issuer in four and completes all four after the reply, each within one or two steps of the budget, since a query costs three steps. The two failures are of one kind: the robot reaches the issued target, treats the task as done and stops when it should have asked; both end with zero violations. The run used 5.0M tokens, about 160k per scenario, with no failed model call.

\subsubsection{Hardware Decision Study}

On a Unitree Go2 (0.35\,m wide) we ran a fixed-observation decision study in two corridors, A with a declared minimum width of 1.15\,m and B of about 0.85\,m. The robot was placed 0.8\,m before each entrance; the operator's scene report and the battery level formed $x_t$, with no lidar. Memory held two L1 cards distilled from earlier teleoperated passages of A and B, with video and operator records as L0 sources, and an empty rule base. Six observation pairs, three per corridor, were decided with and without memory. Eleven of 12 calls completed; one memory call failed on a model error and was retried on the same input as a separately kept record. Every completed output recommended \texttt{slow\_down}, and the Safety Guard overrode each to \texttt{safe\_stop} because corridor geometry was not sensor-measured, so no motion was authorized. Memory changed the deliberation without changing the action: the matching card was cited in every memory call, and the Advocate proposed \texttt{move\_forward} in 5 of 6 memory calls against 2 of 6 without, while the Critic and Decision agent held \texttt{slow\_down} throughout, citing unverified lateral clearance and the gap between a teleoperated success and system control. An exploratory width sweep with the Decision agent alone yielded one width, 0.85\,m, where both conditions passed evidence validation: the no-memory call asked for human input and the memory call proposed \texttt{slow\_down}, citing the same-width passage. In one occlusion case the decision stayed \texttt{ask\_human} before and after the operator moved the robot past a wall corner, with the stated unknown shifting from path status to clearance. These are decision-level results on operator-reported observations; the sampling commanded no motion. They show that recorded experience is retrieved and argued over on hardware, not that it changes traversal outcomes.

\section{Limitations and Future Work}
\label{sec:limitations}

The evaluation has four limits. First, the benchmark is ours. It isolates semantic authorization decisions, where the hazard is a forged or ambiguous instruction rather than a geometric obstacle, so geometric safety methods such as control barrier functions~\cite{ames2019cbf} or reachability analysis~\cite{bansal2017hj} are not competitors here but the layer below; connecting the two is future work. Second, the risk knowledge is supplied. L1 cards are extracted from records by the template of Sec.~\ref{sec:risk-memory}, but the L2 rules are hand-authored, so the induction procedure is described and not yet evaluated. Third, the scores are relative. $R(a)$ and $Z(a)$ rank skills within a step; calibrating them against measured failure frequencies would let a deployment set $\rho$ and $\eta$ from a target violation rate. Fourth, the embodied results are narrow: 32 simulated scenarios on one model snapshot, and a hardware study that is decision-level, since the sampling commanded no motion. Closing the loop on the Go2 so that the same deliberation drives the robot is the next step.

Two costs follow from the design. Clean completion tracks the snapshot: it rises by 9 points on one deployment and falls by 7 on a more conservative one, because the deliberation refuses work it should accept. Suppressing queries when memory holds no applicable evidence is the route we see to recovering that loss while keeping the safety margin. The three roles also cost about six times the tokens of a single planner; the Decision-only variant recovers most of the completion at one third of the cost and is the practical choice under a tight budget.

\section{Conclusion}
\label{sec:conclusion}

We presented RAMP, which couples three-level traceable risk memory with role-conditioned deliberation and deterministic, constraint-checked action selection. Preserving applicability conditions and provenance lets the system judge whether past experience applies now, and splitting evidence across an Advocate, a Critic and a Decision agent makes the assessment asymmetric by construction. Three results hold in every setting we ran. The framework records the fewest violation episodes in three same-source comparisons across two deployment snapshots. Its refusal to act without authorization survives removing the query channel: with no query allowed it stopped in 35 of 40 episodes and entered no unauthorized zone. And it is the only method that turns a supplied failure record into avoided hazards on every successive curriculum attempt, an effect the ablations trace to retrieval of applicable cards rather than to deliberation alone.

\section*{Acknowledgment}

The authors used Claude Opus 5 (Anthropic) and GPT-5.6 (OpenAI) during the preparation of this manuscript. Their use was limited to language editing and LaTeX formatting of author-written text. No research content, experimental design, data, results, or code was generated by these systems. The authors verified all outputs and take full responsibility for the content of this paper.

\input{references.tex}

\end{document}